%% file: main.tex
\pdfoutput=1
\PassOptionsToPackage{table}{xcolor}
\PassOptionsToPackage{hyphens}{url}
\documentclass[logo]{sofa_lab_2026}

\graphicspath{{./}}

\usepackage[numbers,sort&compress]{natbib}
\usepackage{fontawesome5}
\usepackage{adjustbox}
\usepackage{xparse}
\usepackage[scaled=0.9]{helvet}

\input{Sections/_preamble}
\input{Sections/_macros}

\title{Reciprocal World--Action Pretraining for Action-Only Control Across Embodiments}

\makeatletter
\gdef\@author{%
  \begin{tabular}{@{}c@{}}
  {\Authfont Lixuan He$^{1}$\quad Howard Ji$^{1}$\quad Howard Xiao$^{1}$\quad Chenyuan Zhou$^{1}$\quad Yang You$^{1}$}\\[2pt]
  {\Authfont Yi Ma$^{2}$\quad Yining Hong$^{1,*}$\quad Gordon Wetzstein$^{1,*}$\quad Leonidas Guibas$^{1,*}$}\\[4pt]
  {\Affilfont $^{1}$Stanford University\quad $^{2}$University of California, Berkeley\quad $^{*}$Equal advising}
  \end{tabular}}
\makeatother

\newcommand{\badge}[3]{%
  \mbox{\href{#2}{%
    \IfFileExists{#1}%
      {\raisebox{-0.2\height}{\includegraphics[height=1em]{#1}}\hspace{0.3em}}%
      {}%
    \texttt{#3}%
  }}%
}
\newcommand{\coderepo}{\badge{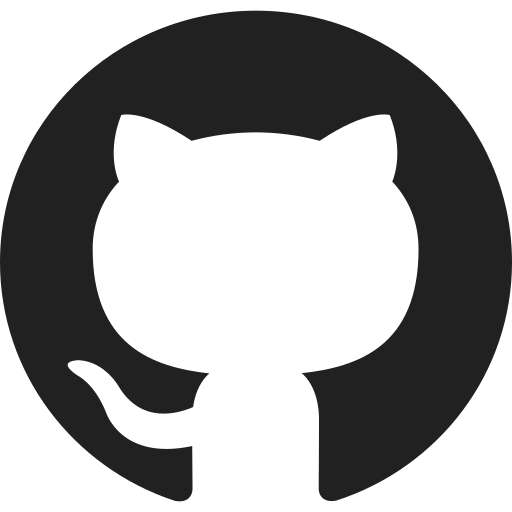}{https://github.com/lixuan27/JAM-official}{github.com/lixuan27/JAM-official}}

\teaser{%
  \includegraphics[width=.86\linewidth,trim=0bp 64bp 27bp 147bp,clip]{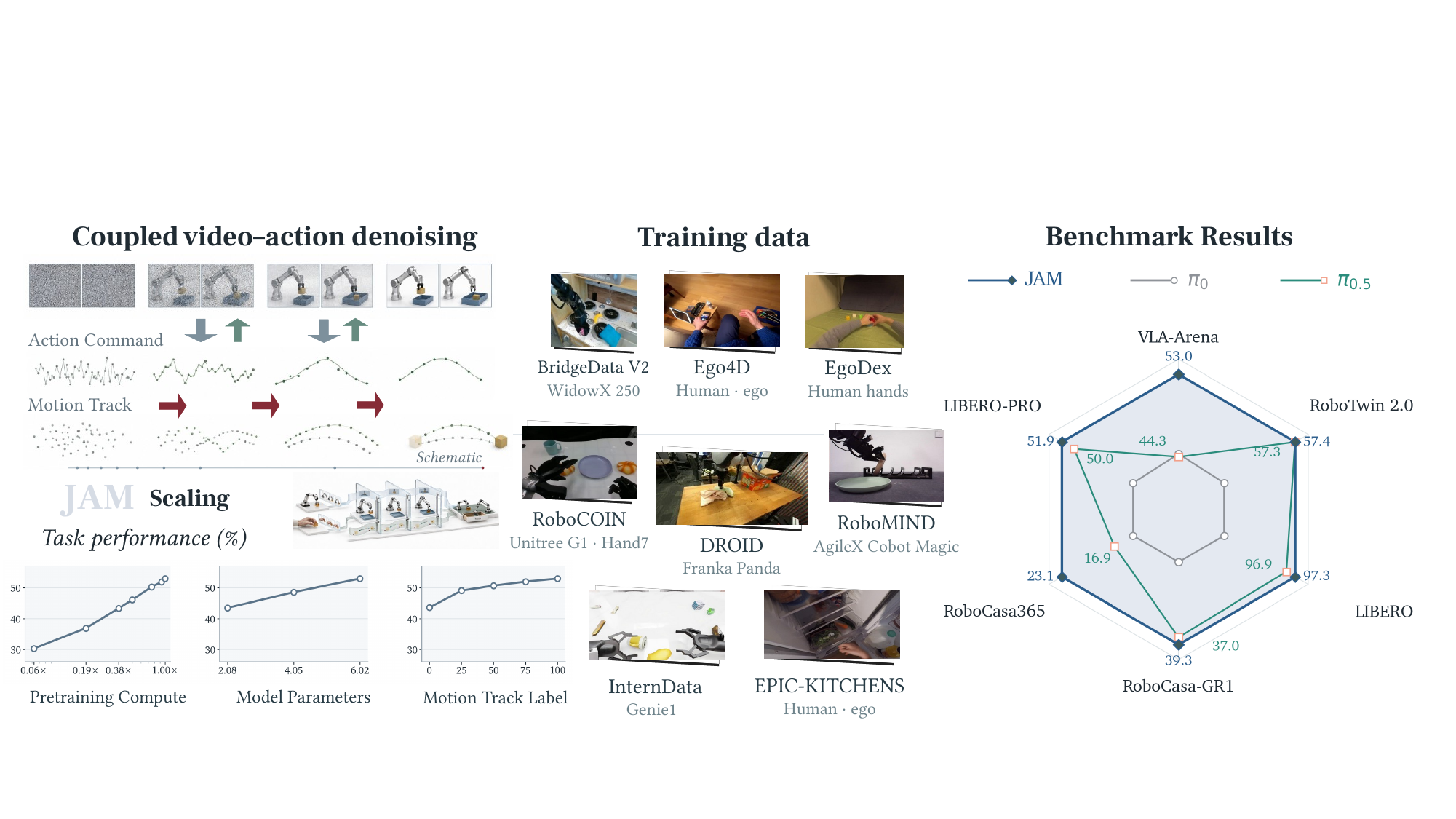}\par
  \captionsetup{skip=4pt}%
  \captionof{figure}{\textbf{JAM overview.} World and action streams are jointly denoised with two-way coupling and 2D Motion Track supervision (\textbf{top left}). JAM pretrained on robot and human data (\textbf{middle}) scales with compute, parameters, and Motion Track labels (\textbf{bottom left}; VLA-Arena success as in Figures~\ref{fig:mechanisms} and~\ref{fig:scaling}), and transfers across six benchmarks (\textbf{right}; radii are normalized per benchmark).}%
  \label{fig:teaser}%
}

\fancypagestyle{firststylemail}[firststyle]{%
  \fancyfoot[L]{\footerfont\faEnvelope[regular]\enspace Email: \href{mailto:lixuanhe@stanford.edu}{\texttt{lixuanhe@stanford.edu}}}%
}

\begin{document}
\maketitle

\input{Sections/0_Abstract}
\thispagestyle{firststylemail}

\clearpage
\setcounter{tocdepth}{2}
\makeatletter\patchcmd{\l@section}{\addvspace{1.0em \@plus\p@}}{\addvspace{0.55em \@plus\p@}}{}{}\makeatother
{\small\setlength{\parskip}{0pt}\tableofcontents}
\clearpage

\input{Sections/1_Introduction}
\input{Sections/2_RelatedWork}
\input{Sections/3_JointModeling}
\input{Sections/4_Experiments}
\FloatBarrier
\input{Sections/5_Conclusion}

\section*{LLM Usage Statement}
\label{app:llm-use}
In this work, we used generative AI tools, including GPT-6 Astra and Claude Opus 5.5, to assist in implementing the methods, including code implementation and experiment execution during the later stages of the project. We did not use generative AI tools to develop theoretical models or conceptual frameworks; formulate mathematical claims; provide critical ingredients for proving mathematical claims; write proofs; propose or refine hypotheses; or design research methodology or experiments.

Additionally, we used generative AI tools to improve the wording and readability of the manuscript through discussions with the authors about writing and presentation, correct grammatical errors, and assist in writing and editing code. The experiments were designed by the authors. The authors reviewed and verified the AI-assisted implementations and experimental results. The authors take responsibility for the final content of this work.

\renewcommand{\bibfont}{\small}
\setlength{\bibsep}{2pt plus 1pt}
\bibliography{jam}
\bibliographystyle{plainnat}

\clearpage
\input{Sections/A_Appendix}

\end{document}

%% file: Sections/_preamble.tex
\usepackage[T1]{fontenc}
\usepackage{microtype,amsmath,amssymb,bm,graphicx,booktabs,tabularx,array,multirow}
\usepackage{xcolor}
\usepackage{tikz}
\usetikzlibrary{arrows.meta,positioning,calc,fit,backgrounds}
\usepackage{enumitem,placeins,float,wrapfig}
\usepackage[hyphens]{url}
\usepackage{xurl}
\definecolor{world}{HTML}{698698}
\definecolor{action}{HTML}{B39471}
\definecolor{visualtrack}{HTML}{B5838A}
\newcolumntype{Y}{>{\raggedright\arraybackslash}X}
\definecolor{jamrow}{HTML}{EAF3FA}
\definecolor{tableband}{HTML}{F1F4F6}
\definecolor{tableink}{HTML}{314B60}
\newcommand{\jamshade}{\rowcolor{jamrow}}
\newcommand{\panelrow}[2]{\rowcolor{tableband}\multicolumn{#1}{l}{\rule{0pt}{2.3ex}\textcolor{tableink}{\textbf{#2}}}\\\addlinespace[2pt]}

\newcolumntype{R}{>{\raggedleft\hspace{0pt}\arraybackslash}X}
\newcolumntype{C}{>{\centering\hspace{0pt}\arraybackslash}X}

\providecommand{\doi}{}\renewcommand{\doi}[1]{doi:~\url{#1}}

%% file: Sections/_macros.tex
\newcommand{\sys}{JAM}
\def\gnumsign#1#2\relax{\ifx-#1$-$#2\else\ifx+#1$+$#2\else#1#2\fi\fi}
\newcommand{\gnum}[1]{\gnumsign#1\relax}
\newcommand{\gnumb}[1]{\textbf{\gnumsign#1\relax}}

%% file: Sections/0_Abstract.tex
\begin{abstract}
World Action Models (WAMs), which jointly predict future observations and robot actions, have emerged as a promising paradigm for generalist robot control. Their effectiveness is closely tied to how world and action predictions are coupled during pretraining. Existing WAMs condition one modality on the other, merge both into a shared token sequence, or use multi-stream joint attention between world, action, and text. However, these designs restrict information to one direction or let the high-dimensional world signal dominate the compact action signal. We introduce \textbf{JAM} (\textbf{J}oint World--\textbf{A}ction \textbf{M}odeling), a WAM pretraining framework in which world and action streams exchange information through MM-DiT-style joint attention, while text conditions both streams. JAM further uses 2D Motion Tracks to provide an embodiment-agnostic image-space target that makes world--action correspondence explicit and extends supervision to action-free human videos. Pretrained primarily on action-labeled robot data, JAM scales consistently with compute and model capacity. Across six simulation benchmark families and real-world experiments, the same pretrained JAM model adapts to single-arm, bimanual, mobile, and humanoid embodiments. The benefit of coupling comes from pretraining, not from generating the future at test time: coupling in both directions improves closed-loop success over decoupled streams, whereas either direction alone does not, and without retraining the adapted weights act as an action-only policy that matches or exceeds joint sampling on humanoid and mobile manipulation. Clamping the world stream to an observed future yields an inverse-dynamics model whose advantage over the policy grows with pretraining. Code is available at \coderepo.

\end{abstract}

%% file: Sections/1_Introduction.tex
\section{Introduction}

Video world models learn how visual scenes evolve over time~\citep{vjepa2,tesseract,abotphysworld,a2world} and are increasingly used in robotics as action-conditioned simulators, policy evaluators, and planners~\citep{enerverseac,worldeval,worldgym,cosmos}. World Action Models (WAMs) extend this idea by jointly predicting future observations and robot actions within a single pretrained model~\citep{uwm,tauzerowm,cosmos,tcidm,fastwam}. Compared to Vision-Language-Action (VLA) policies that map visual and language context directly to actions~\citep{fast,hybridvla,unifiedvla,pi05,spatialvla,openvlaoft,dexvla}, WAMs additionally learn the effect of actions on the world and have achieved competitive performance~\citep{cosmos,fastwam,motus,causalworld}. Joint prediction in WAMs is motivated by the reciprocal relationship between world and action, in which an action constrains how the world evolves and an observed change in the world constrains which actions could have caused it. Pretraining should therefore couple world and action predictions so that each objective shapes the representations the other uses. The benefit of joint prediction depends substantially on how this coupling is realized during pretraining.

Existing WAMs couple world and action through one-way conditioning, shared-residual joint attention, or multi-stream joint attention that also includes text in the joint token exchange. Cross-attention and adaptive normalization mainly use one modality as a signal for the other~\citep{a2world,motionimagediffusion}, while unified-token models share projections and residual states across modalities~\citep{uwm,cosmos,wamzeroshot}. MM-DiT and MoT instead assign each modality its own projections and residual computation while attending globally over the combined tokens~\citep{esser2024scalingrectifiedflowtransformers,liang2025mixtureoftransformerssparsescalablearchitecture}. Motus~\citep{motus} adopts this MM-DiT-style pattern for world, action, and vision-language understanding together. We introduce \textbf{JAM} (\textbf{J}oint World--\textbf{A}ction \textbf{M}odeling), a WAM pretraining framework that couples the world and action streams through MM-DiT-style joint attention, with text conditioning both streams through cross-attention. Independently corrupted world and action variables interact at every layer, so joint sampling, an action-only policy, and inverse dynamics are conditionals of one pretrained network.

While this reciprocal world--action coupling objective balances how world and action streams exchange information, the model must still learn how actions in a robot's native control coordinates map to changes in future observations. This correspondence is typically supervised only implicitly through joint world--action prediction, making it challenging to learn, especially when pretraining across embodiments with incompatible action spaces. To establish explicit world--action correspondences during pretraining, we additionally predict 2D Motion Tracks, which encode image-space displacement, as an embodiment-agnostic prediction target alongside native actions. Motion Tracks further allow us to use egocentric human videos with hand motion during pretraining~\citep{egodex,beinghzero,humanactivityvla,dreamgen}. Our experiments separate pretraining from inference: coupling helps only when both directions are present during pretraining, whereas the adapted model acts as well or better without generating future observations. To summarize our contributions:
\begin{itemize}[leftmargin=*,itemsep=1pt,parsep=0pt,topsep=2pt]
    \item We propose JAM, a WAM pretraining framework that couples the world and action streams through MM-DiT-style joint attention, with text conditioning both through cross-attention. World and action variables are corrupted independently, so joint sampling, action-only control, and inverse dynamics are conditionals of one network. In controlled pretraining comparisons, reciprocal coupling improves closed-loop control over decoupled streams, whereas coupling in either direction alone does not.
    \item We demonstrate Motion Tracks as an embodiment-agnostic prediction target in WAM pretraining, tying native robot actions to their visual effects in the world and bringing egocentric human videos into pretraining.
    \item We show that joint world--action pretraining does not require joint generation at test time: the adapted weights act without retraining as an action-only policy that matches or exceeds joint sampling on a humanoid and a mobile manipulator, and as an inverse-dynamics model whose advantage grows with pretraining. JAM improves with compute and model capacity and is evaluated on six simulation benchmark families and real robots.
\end{itemize}

%% file: Sections/2_RelatedWork.tex
\section{Related Work}

\subsection{World Action Models (WAMs) and world-action coupling}
Large-scale video pretraining enables models to effectively learn how scenes change over time, either by predicting future representations or by generating future frames \citep{wan,vjepa2,tesseract}. Embodied
world models then make scene dynamics controllable by conditioning future observations on language,
actions, or trajectories \citep{enerverseac,abotphysworld,vidar,manipdreamer,ctrlworld}. WAMs extend this by learning future observations and actions within one pretraining system through video-action diffusion, latent actions, modality-independent corruption, and flexible noise schedules \citep{uwm,tauzerowm,unifiedvideoaction,motus}. More recent WAMs use predicted video as policy context, center world learning on actions, or decode actions without test-time future frame generation \citep{tcidm,wamzeroshot,gigaworldpolicy,fastwam}, enabling them to turn
generated dynamics into planning context, policy supervision, action evaluation, and synthetic experience \citep{largevideoplanner,videogeneratorspolicy,dreamgen,saydreamact}. Their architectures differ in how information moves between modalities. Some systems condition a target stream through cross-attention or adaptive normalization \citep{a2world,motionimagediffusion}; others concatenate video and action tokens under shared or causal self-attention \citep{uwm,cosmos,wamzeroshot}. MM-DiT introduced modality-specific projections and residual streams with joint attention across the combined token set \citep{esser2024scalingrectifiedflowtransformers}, while Mixture-of-Transformers extends this principle by separating attention, normalization, and feed-forward parameters by modality under global self-attention \citep{liang2025mixtureoftransformerssparsescalablearchitecture}. Motus applies related expert-specific projections and shared multi-stream attention to latent-action world modeling \citep{motus}. JAM adopts this established multi-stream joint-attention pattern rather than proposing a new attention operator. Its contribution is a WAM pretraining formulation in which independently corrupted world, native-action, and Motion Track targets share the block at every layer, and Motion Track supervision connects executable robot controls with visible robot and human motion across embodiments.

\subsection{Visual motion representations in embodied learning}
An action trajectory is a continuous sequence in a robot's native control coordinates, whereas a
Motion Track is the image-plane path of a visible point over time. Visual motion representations
have progressed from dense two-frame optical flow
\citep{fischer2015flownetlearningopticalflow,sun2018pwcnetcnnsopticalflow,teed2020raftrecurrentallpairsfield,xu2022gmflowlearningopticalflow}
to
long-horizon point trajectories that retain correspondence through deformation and occlusion
\citep{doersch2023tapvidbenchmarktrackingpoint,harley2022particlevideorevisitedtracking,doersch2023tapirtrackingpointperframe,wang2023tracking,cotracker},
and to spatial tracks and
articulation fields that express motion in three dimensions
\citep{xiao2024spatialtrackertracking2dpixels,eisner2024flowbot3dlearning3darticulation}. Embodied
systems use these representations throughout the learning pipeline. Flow fields and trajectory
sketches guide planning at inference time
\citep{xu2024flowcrossdomainmanipulationinterface,gu2023rttrajectoryrobotictaskgeneralization};
tracked correspondences support few-shot imitation and
residual policy adaptation \citep{vecerik2023robotaptrackingarbitrarypoints,track2act}; and
pretraining learns point dynamics, motion images, latent actions, or hand motion from video before
downstream control \citep{atm,motionimagediffusion,motus,egodex}. JAM builds on this progression by
generating Motion Tracks as a shared pretraining target for human and robot video while retaining
native robot actions for execution. Our controlled studies measure how track form, density, and
supervision coverage shape downstream control.

\subsection{Cross-embodiment pretraining}
Generalist policies extend action learning across bodies and tasks through robot data, simulation,
and heterogeneous control interfaces \citep{grootn1,geminirobotics,agibotcolosseo,robotwin,action100m}.
Human and egocentric demonstrations broaden this experience through visible hand and object motion
\citep{beingh0,beinghzero,innon,humanactivityvla}. Cross-embodiment world-action models further use
hands, skeletons, handheld views, active perception, tactile signals, and force-grounded interaction
to identify structure that survives changes in embodiment
\citep{egodex,oscar,mvumi,activeumi,freetacman,hoidataset}. JAM factors this problem into native
motor actions for execution and Motion Tracks for shared visual change.

%% file: Sections/3_JointModeling.tex
    \section{Reciprocal World and Action Pretraining Across Embodiments}
\label{sec:method}

\subsection{Prediction and coupling preliminaries}

Let $h=(o_0,\ell,s)$ collect the current observation, language instruction, and proprioceptive state,
using a learned null token when state is absent. Encoded future observations $z$, native motor-action
chunks $a$, and image-space Motion Tracks $\mathrm{tr}$ define
$p_\theta(z,a\mid h)$ or $p_\theta(z,a,\mathrm{tr}\mid h)$.

For world and action tokens $H_w$ and $H_a$, cross-attention updates one stream from the other as
$\operatorname{CA}(a\leftarrow w)=\operatorname{Attn}(Q_a,K_w,V_w)$. Bidirectional
cross-attention adds the reverse direction as another sublayer. Joint attention instead applies
$\operatorname{JA}(w,a)=\operatorname{Attn}(Q_{[w;a]},K_{[w;a]},V_{[w;a]})$, placing both
modalities in one residual sequence. MM-DiT and MoT retain modality-specific projections and
residual computation while applying attention over the combined token set
\citep{esser2024scalingrectifiedflowtransformers,liang2025mixtureoftransformerssparsescalablearchitecture}.
JAM adopts this multi-stream joint-attention operator for world and action tokens; the WAM-specific
design lies in the prediction variables, corruption process, and heterogeneous
supervision described below.

For each generated modality $m\in\{w,a,\mathrm{tr}\}$, let $x^w=z$, $x^a=a$, and
$x^{\mathrm{tr}}=\mathrm{tr}$. Independent standard Gaussian noise $\epsilon^m$ and corruption level
$\tau_m$ define rectified-flow training:
\begin{equation}
 x^m_{\tau_m}=(1-\tau_m)x^m+\tau_m\epsilon^m,
 \qquad u^m=\epsilon^m-x^m.
 \label{eq:flow}
\end{equation}
JAM predicts every velocity from the corrupted variables and clean conditions:
\begin{equation}
 (v^w_\theta,v^a_\theta,v^{\mathrm{tr}}_\theta)
 =F_\theta(z_{\tau_w},a_{\tau_a},\mathrm{tr}_{\tau_{\mathrm{tr}}};
 h,\tau_w,\tau_a,\tau_{\mathrm{tr}}).
 \label{eq:prediction}
\end{equation}
Independent corruption covers distinct uncertainty combinations across modalities \citep{uwm},
while reciprocal coupling turns their prediction objectives into a shared representation.

\input{Figures/framework}

\subsection{Reciprocal computation across streams}
JAM instantiates the MM-DiT-style block with two generative streams. The world stream retains a pretrained video transformer's latent embeddings, blocks, and output
projection. The action stream contains a state token followed by action and Motion Track tokens, with
separate input projections and noise-dependent adaptive normalization for each token type. Both
streams receive the language condition. Their residual widths may differ, while their attention
projections share a common head geometry.

At every coupled layer, each stream forms its own queries, keys, and values. World queries attend to
world and action-stream keys, and action-stream queries attend to action-stream and world keys. For
stream $m$ and the other stream $\bar m$,
\begin{equation}
 H'_m=H_m+P_m\,\operatorname{Attn}
 \bigl(Q_m,[K_m;K_{\bar m}],[V_m;V_{\bar m}]\bigr),
 \label{eq:coupling}
\end{equation}
where $P_m$ maps the attention output to the residual width. Each block then applies language
cross-attention and a feed-forward update. Motion Track tokens remain in the action stream and
participate in the same reciprocal exchange. Figure~\ref{fig:framework} summarizes the architecture.

The current observation forms a clean prefix in the world
sequence. Prefix queries read the clean prefix, while generated world tokens read the prefix and the
action stream. The state token provides clean action context and is excluded from the generation
loss.

As in an earlier WAM~\citep{uwm}, the corruption levels also select conditionals of the same network at
inference. Holding the future video at $\tau_w{=}1$ for every denoising step gives the policy
$p_\theta(a\mid h)$ without generating video; the world stream still runs on the noise, and the action stream still
reads its encoding of the current observation. Clamping
the world variable to an observed future ($\tau_w{=}0$) gives inverse dynamics
$p_\theta(a\mid h,z)$, which the action stream can express only through the keys and values of the
future world tokens it reads. Between joint sampling and the action-only policy, an \emph{action-first}
schedule lets the action follow the joint schedule while the video stays at noise for the first half of
the steps.

\subsection{Motion Track pretraining across embodiments}
\input{Figures/visual_tracks}
JAM factors behavior into native actions for execution and Motion Tracks for sharing across
embodiments. Source adapters map available end-effector, gripper, and joint coordinates into a typed
layout while preserving rotation geometry and a common gripper convention. Motion Tracks encode the
visible effects of robot and human motion in image space.

A Motion Track expresses displacement from an observation-time anchor. For point $k$ at future time
$t$, let $q_{t,k}$ be its image-normalized position, $q_{0,k}$ its anchor, and $b_{t,k}$ its
observability. The target is
\begin{equation}
 \mathrm{tr}_{t,k}=\bigl[g(q_{t,k}-q_{0,k}),\;2b_{t,k}-1\bigr],
 \label{eq:motion-tracks}
\end{equation}
where $g$ is a fixed displacement gain. Robot examples combine actuator-aligned points with scene
probes supplied by point tracking \citep{cotracker}; human examples project hand poses through
camera calibration and combine pose confidence with visibility \citep{egodex}. Actuator points
anchor at their observed position and scene probes at their current-frame query. Image normalization
places both on a fixed-view canvas.

Motion Track tokens use dedicated projections and adaptive normalization within the action stream.
Video, action, and track variables are corrupted independently. At every reciprocal layer, action
and track queries read world keys and values, while world queries read the combined action-stream
keys and values. The objective in
Equation~\ref{eq:objective} trains robot batches with video, native actions, and tracks,
and human batches with video and tracks. This factorization learns a shared account
of visual change while retaining native coordinates for execution, so downstream adapters can
transfer motion-to-visual-change correspondence across cameras, action spaces, and embodiments.
Figure~\ref{fig:motion-tracks} summarizes the interface.

\subsection{Pretraining objective}
With $\mathcal{B}_m$ the examples that carry modality $m$, the objective is
\begin{equation}
 \mathcal{L}=\sum_{m\in\{w,a,\mathrm{tr}\}}\lambda_m
 \frac{1}{|\mathcal{B}_m|}
 \sum_{i\in\mathcal{B}_m}
 \omega(\tau_{m,i})\,
 \operatorname{MSE}_{M_i^m}\!\left(v^m_{\theta,i},u_i^m\right),
 \label{eq:objective}
\end{equation}
where $\lambda_m$ controls each modality, $\omega$ weights its noise level, and
$\operatorname{MSE}_{M^m}$ is taken over the coordinates defined for that target. The same reciprocal model
thus learns from robot and human data without translating human motion into robot control coordinates.

%% file: Figures/framework.tex
\begin{figure*}[t]
\centering
\includegraphics[width=\linewidth]{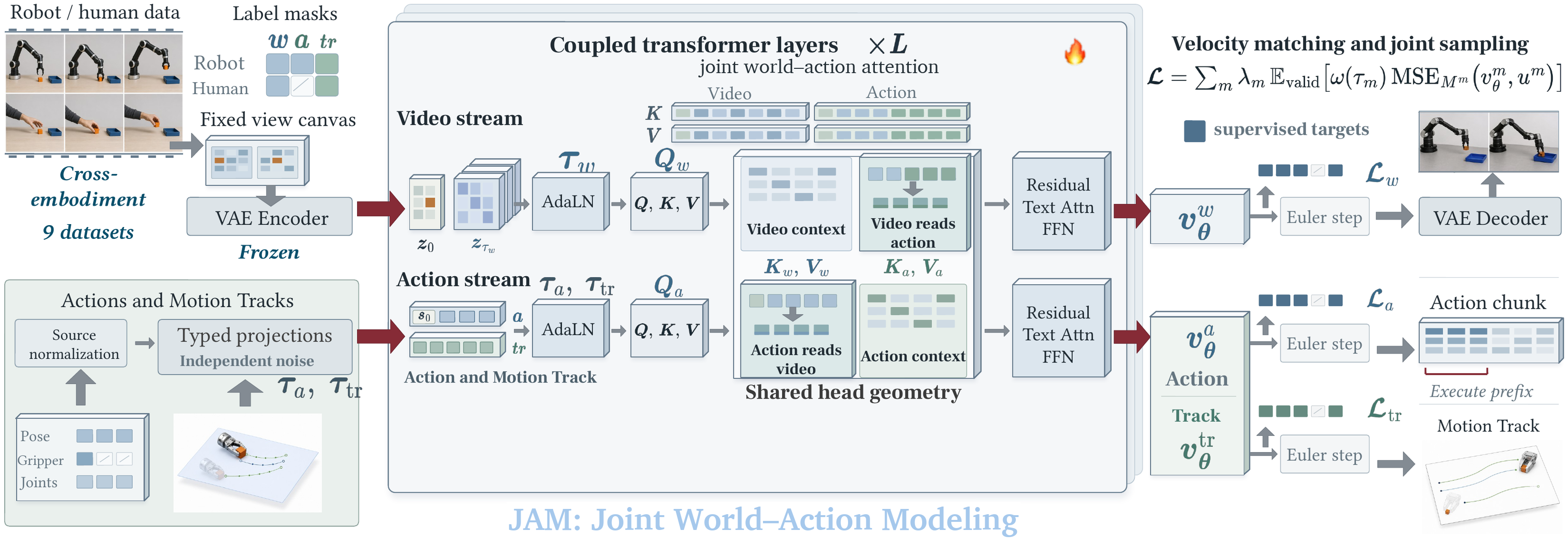}
\caption{\textbf{How action learning enters world pretraining.}
Independently corrupted future-video,
action, and Motion Track tokens exchange information through MM-DiT-style joint attention while the current
observation remains clean. Velocity matching jointly predicts future video, actions, and
Motion Tracks.}
\label{fig:framework}
\end{figure*}

%% file: Figures/visual_tracks.tex
\begin{figure}[t]
\centering
\includegraphics[width=.6\linewidth]{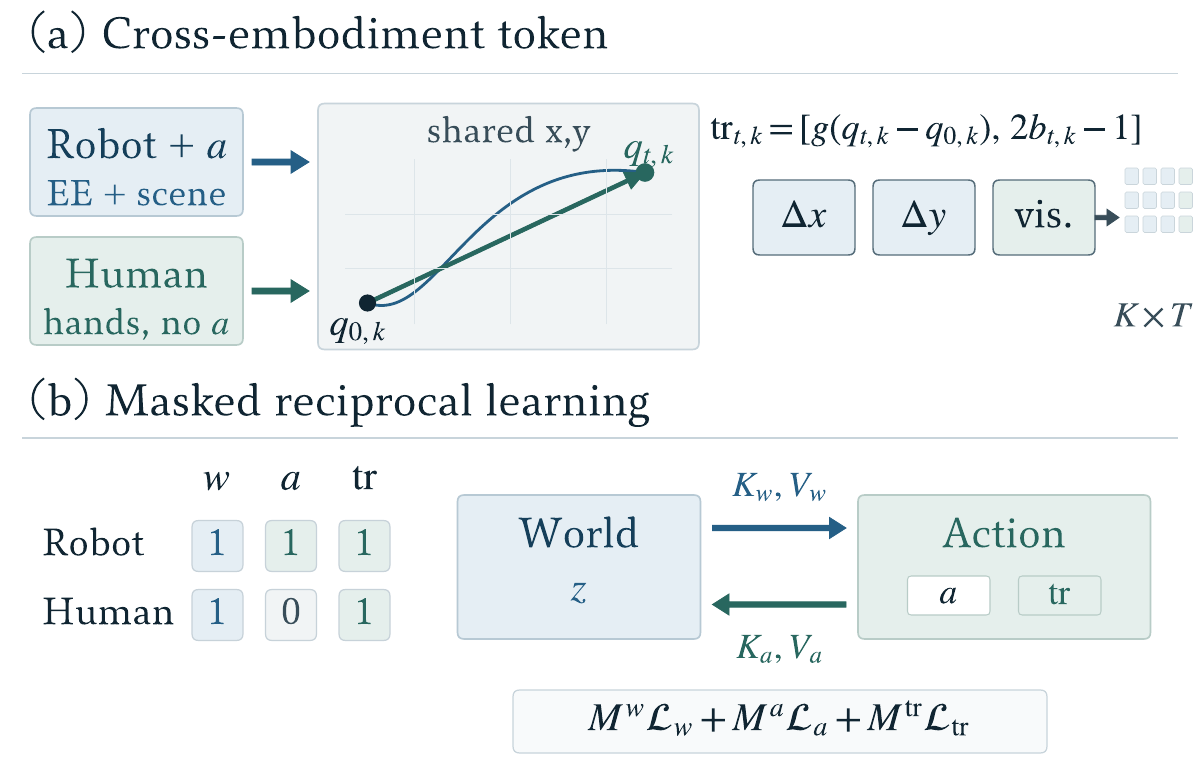}
\caption{\textbf{Motion Track pretraining interface.} Robot and human motion share
image-space track tokens while native controls retain source-specific coordinates; both are
predicted through the reciprocal world and action streams.}
\label{fig:motion-tracks}
\end{figure}

%% file: Sections/4_Experiments.tex
\section{Experiments}
\label{sec:experiments}

\subsection{Experimental setup}
\input{Tables/main_panels_a}
JAM pretrains on quality-filtered robot demonstrations, simulated trajectories, and egocentric videos.
Each window pairs language and the current observation with future frames plus available state,
native action, and Motion Track targets. Frozen video and text encoders provide representations,
while source adapters map embodiment-specific controls and image-space tracks into typed layouts.
Source-specific microbatches, temperature sampling, and per-modality objectives balance the mixture and
optimize observed targets. Simulation contributes 46.97\% of the pretraining sampling allocation. The mixture combines real-robot, simulation, and egocentric data; Appendix~\ref{app:details} summarizes its dataset composition.
Downstream adaptation retains reciprocal training and follows each benchmark's demonstrations,
evaluation splits, and metrics. Modality-specific integration schedules support joint future
sampling and action-only inference.
We compare JAM with VLA models
OpenVLA \citep{openvla}, NORA \citep{nora},
$\pi_0$ \citep{pi0}, $\pi_0$-FAST \citep{fast}, $\pi_{0.5}$ \citep{pi05},
X-VLA \citep{xvla},
StarVLA \citep{starvla}, MolmoAct \citep{molmoact}, ABot-M0
\citep{yang2026abotm0vlafoundationmodel}, GR00T-N1.5, and GR00T-N1.6 \citep{grootn1,grootn15}; world-action
models Fast-WAM \citep{fastwam}, Motus \citep{motus},
AHA-WAM \citep{ahawam}, X-WAM \citep{guo2026unified4dworldaction}, GigaWorld-Policy
\citep{gigaworldpolicy}, UWM \citep{uwm}, DreamZero \citep{wamzeroshot}, and LingBot-VA \citep{causalworld};
the task-specific Diffusion Policy \citep{diffusionpolicy}; and, on LIBERO, WorldVLA \citep{worldvla}, DreamVLA
\citep{dreamvla}, UniVLA \citep{unifiedvla}, and Light-WAM \citep{lightwam}. Appendix~\ref{app:details} reports the training and evaluation protocol, while
Appendix~\ref{app:baseline-reference} describes the backbones and baselines.

\subsection{Main result}

Tables~\ref{tab:vla_arena}--\ref{tab:mobile} adapt pretrained JAM to benchmark-specific observations, native actions, and demonstrations across progressively different embodiments.
Unless stated otherwise, all experiments start from the 140K pretrained checkpoint. All main tables report joint sampling, fixed in advance for every benchmark; action-only control of the same weights raises RoboCasa-GR1 success from 39.3 to 47.6 (Section~\ref{sec:action-only}).
\input{Tables/libero_standard}
The benchmarks span language-conditioned tasks graded by difficulty in safety, distractor,
extrapolation, and long-horizon suites (VLA-Arena~\citep{zhang2026vlaarena}), randomized dual-arm
control (RoboTwin 2.0), the original and perturbed suites of a fixed-base Franka (LIBERO and LIBERO-PRO),
and mobile and humanoid control (RoboCasa365 and RoboCasa-GR1).
On VLA-Arena, \sys's mean success rate is above that of $\pi_0$, $\pi_0$-FAST, $\pi_{0.5}$, GR00T-N1.6,
Motus, and DreamZero (task-cluster 95\% interval excludes each published value), with a higher point
estimate at every difficulty level. Across the benchmarks, JAM consistently ranks among the top-performing methods: it performs
competitively with state-of-the-art VLA policies and world-action models, achieving the highest
success on RoboTwin 2.0 clean, the highest RoboCasa365 mean, and the best LIBERO-PRO mean, while remaining
below the strongest VLA policies on RoboCasa-GR1.
\par\medskip
\input{Tables/mobile}

\subsection{Action-only control across embodiments}
\label{sec:action-only}
\begin{table}[t]
\centering\footnotesize\setlength{\tabcolsep}{3pt}
\begin{tabular*}{\linewidth}{@{\extracolsep{\fill}}lcccc@{}}
\toprule
Benchmark & Joint & Action-only & Action-first & Inv./pol. \\
\midrule
RoboCasa-GR1 & 39.3\,{\scriptsize$\pm$2.8} & \textbf{47.6}\,{\scriptsize$\pm$2.8} & 40.1\,{\scriptsize$\pm$2.8} & 0.33 \\
RoboCasa365 Atomic & 48.8\,{\scriptsize$\pm$3.3} & \textbf{49.7}\,{\scriptsize$\pm$3.3} & 48.3\,{\scriptsize$\pm$3.3} & 0.22 \\
\bottomrule
\end{tabular*}
\caption{\textbf{Action-only control and inverse dynamics across embodiments.} Success (\%), $\pm$: 95\%
binomial half-width over 1{,}200 (GR1) and 900 (Atomic) episodes; Inv./pol.: inverse over policy action error.}
\label{tab:action-only}
\end{table}
Table~\ref{tab:action-only} pairs action-only control and the action-first schedule with joint sampling
of the shared foundation checkpoint on a humanoid and a mobile manipulator.
Holding the future video at noise gives the highest success on both: it raises humanoid success well above
joint sampling and is within its 95\% interval on mobile manipulation. The action-first schedule stays close
to joint sampling, slightly above it on the humanoid and slightly below it on mobile manipulation.
The adapted policy thus does not need to imagine the future to act. Note that the world stream still needs to run, so neither mode saves computation.

\paragraph{Pretraining and inference.} Coupling shapes the features that the action stream learns during
pretraining. At test time, the action stream still reads how the world stream encodes the current observation, even
when the model does not generate the future. This explains why action-only control works without future
prediction.

\paragraph{The world objective itself.} To separate the world objective from the video backbone's initialization
and data, we pretrain two models from the same video backbone that differ only in the world loss, with identical data
order and noise. After 20K steps, the model trained without the world loss has 8\% higher held-out action error under
action-only sampling and 11\% higher error when the future-video tokens are removed from the sequence at
inference. Predicting
the world thus improves the action representation beyond what the video backbone provides, although this comparison
covers a short, single-seed run.

\subsection{Inverse dynamics and the direction of coupling}
\label{sec:inverse-results}
\begin{figure}[t]
\centering
\input{Figures/gen_inverse_b}
\caption{\textbf{Inverse error falls relative to the policy's during pretraining.} Action error of the policy and
of inverse dynamics on 384 held-out windows from each of five robot pretraining datasets (DROID, BridgeData V2,
RoboMIND, InternData, and RoboCasa365) up to the shared 140K foundation checkpoint;
lines are log-log fits, with slopes in parentheses.}
\label{fig:inverse}
\end{figure}
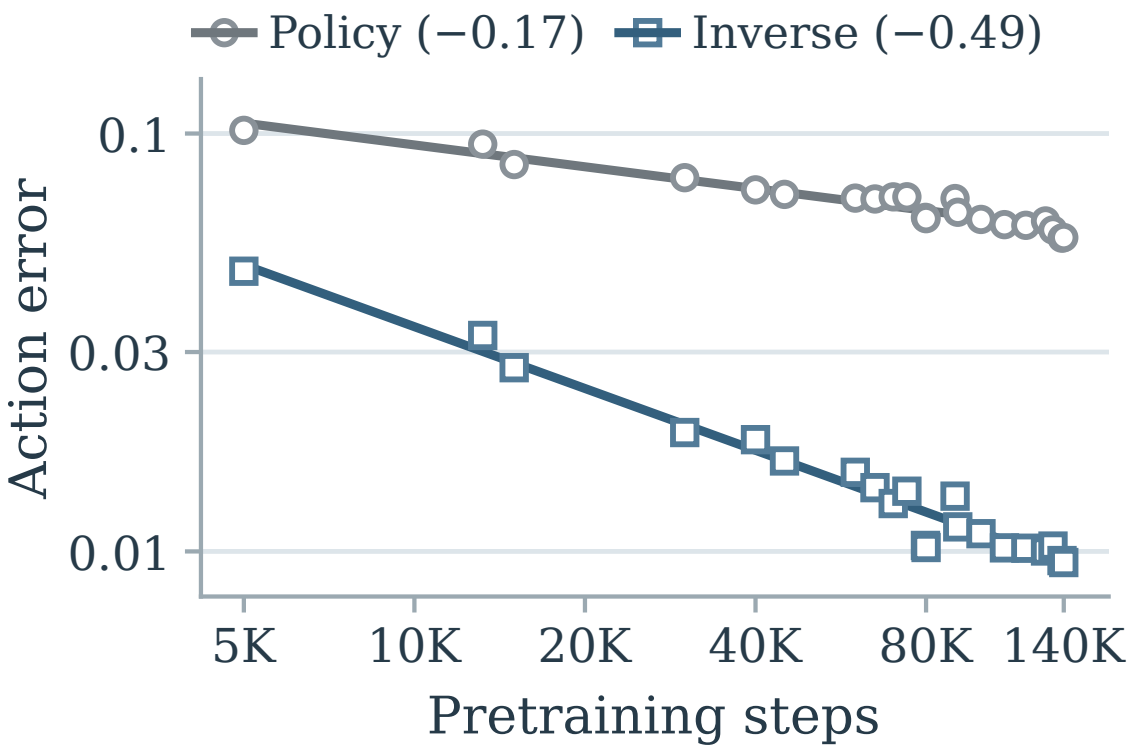
Clamping the world stream to the recorded future turns the pretrained model into an inverse-dynamics
model. Along pretraining the ratio of its action error to the policy error falls from
0.46 at 5K steps to 0.17 at 140K, and inverse error falls with a steeper log-log slope than policy error
(Figure~\ref{fig:inverse}).
The advantage persists after adaptation on both benchmarks of Table~\ref{tab:action-only}.

\begin{table}[t]
\centering\footnotesize\setlength{\tabcolsep}{3.4pt}
\begin{tabular}{@{}lcccc@{}}
\toprule
Coupling & Success & Policy & Inv./pol. & Prediction \\
\midrule
\jamshade\textbf{Reciprocal (JAM)} & \textbf{53.0} & 57.2 & \textbf{0.17} & \textbf{145.8} \\
World$\rightarrow$action & 45.2 & 56.8 & 0.20 & 173.1 \\
Action$\rightarrow$world & 41.9 & 54.1 & 1.00 & 178.2 \\
Decoupled & 46.6 & 54.3 & 1.00 & 173.4 \\
\midrule
Cross-attention & 48.6 & 55.5 & 0.25 & 155.9 \\
Shared-residual & 49.3 & 56.1 & 0.24 & 154.1 \\
\bottomrule
\end{tabular}
\caption{\textbf{Direction and mechanism of world--action coupling.} Six models pretrained for 140K steps
with the main recipe, differing only in coupling. Top: attention masks; bottom: alternative exchange
mechanisms (Shared-residual: shared-residual joint attention). Success: VLA-Arena (\%); errors ($\times 10^3$) on held-out windows, with future prediction given
the recorded action chunk; Inv./pol.\ is 1 by construction where the action stream cannot read the world.}
\label{tab:coupling}
\end{table}
\paragraph{Coupling direction and mechanism.} The top block of Table~\ref{tab:coupling} varies the direction of
coupling, and each direction enables a different capability. When the action stream reads the world stream, the
model can serve as an inverse-dynamics model, whose error is at most one fifth of its policy error. Without this
direction, the two errors are equal by construction. When the world stream reads the action stream, the model can
condition its predicted future on the action. This lowers prediction error only when the reverse direction is also
present: the reciprocal model predicts the future with about 16\% lower error than the world$\rightarrow$action
and decoupled variants, while the action$\rightarrow$world variant does not improve on them. In closed loop on
VLA-Arena, the reciprocal model succeeds 6.4 points more often than the decoupled variant, while both
one-directional variants succeed less often than the decoupled one. Offline policy error does not explain this ranking: the
action$\rightarrow$world variant has the lowest policy error but the lowest success. The success gain therefore comes from
coupling in both directions during pretraining.

The bottom block keeps both directions and changes how the streams exchange information. Cross-attention adds a
sublayer after within-stream self-attention that attends only to the other stream. Shared-residual joint attention
places both modalities in one residual sequence, as in UWM and Cosmos Policy~\citep{uwm,cosmos}. JAM follows
MM-DiT-style multi-stream joint attention
\citep{esser2024scalingrectifiedflowtransformers,liang2025mixtureoftransformerssparsescalablearchitecture}: each
stream keeps its own projections and residual state, and both streams attend jointly to the keys and values of both.
Both alternatives fall between the decoupled variant and JAM in success and policy error, and remain worse than JAM
in inverse dynamics and future prediction.

\subsection{Motion Track ablations}
\begin{figure}[t]
\centering\includegraphics[width=.68\linewidth]{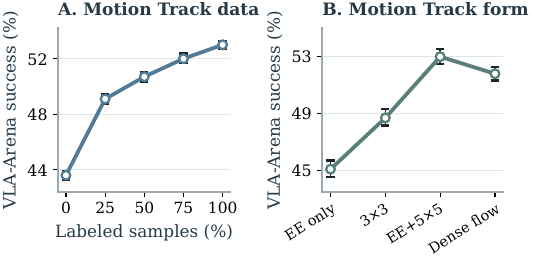}
\caption{\textbf{Motion Track ablations.} VLA-Arena success (\%) when varying \textbf{A} the share of pretraining
samples carrying Motion Track labels and \textbf{B} the tracked points at a fixed labeled share.}
\label{fig:mechanisms}
\end{figure}

Figure~\ref{fig:mechanisms} isolates Motion Track supervision. Raising the share of labeled pretraining
samples from 0 to 100\% lifts VLA-Arena success from 43.6 to 53.0 (panel A). At a fixed labeled share,
end-effector plus $5{\times}5$ grid tracks outperform both sparser tracks and dense flow (panel B): shared
geometric supervision benefits from sufficient exposure and selective spatial support.

\subsection{Scaling behavior of reciprocal pretraining}
\label{sec:scaling}
\begin{figure}[t]
\centering
\includegraphics[width=.68\linewidth]{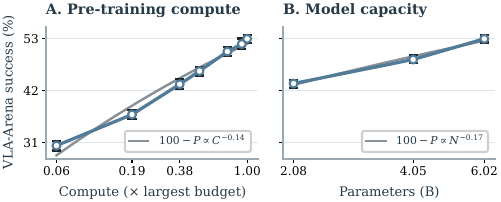}
\caption{\textbf{Scaling pretraining.} VLA-Arena success (\%) against \textbf{A} pretraining compute at 6.02B
parameters, each level a separately trained run, and \textbf{B} model capacity; grey: power-law fit of the residual $100-P$.}
\label{fig:scaling}
\end{figure}
Following \citet{kaplan2020scalinglawsneurallanguage}, Figure~\ref{fig:scaling} varies pretraining
compute (left; 6.02B parameters) and model capacity (right; 2.08B, 4.05B, 6.02B) independently under a
matched full-data recipe. VLA-Arena success $P$ rises from 30.3 to 53.0 across separately trained runs spanning a 16-fold range of compute and
from 43.5 to 53.0 from 2.08B to 6.02B parameters. Along both axes the residual $100-P$ follows a power law,
with fitted exponents of $0.14$ for compute and $0.17$ for parameters. Neither curve saturates at the largest
scale we trained, so longer training and additional capacity provide complementary gains.

\input{Tables/real_world}
\begin{figure*}[t]
\centering
\includegraphics[width=.72\textwidth]{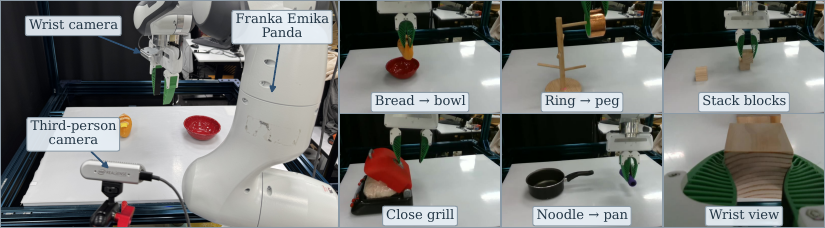}\\[2pt]
\includegraphics[width=.72\textwidth]{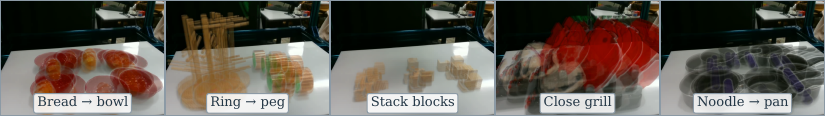}
\caption{\textbf{Real-world setup, rollouts, and randomization.} \textbf{Top:} the Franka Emika Panda workspace with wrist and third-person cameras, in-progress JAM rollouts on each task, and an example wrist-camera view. \textbf{Bottom:} overlaid initial frames of all evaluation episodes.}
\label{fig:real-setup}
\end{figure*}

\subsection{Inference speed}
\label{sec:inference-efficiency}
\begin{table}[t]
\centering
\scriptsize
\setlength{\tabcolsep}{1.5pt}\renewcommand{\arraystretch}{1.02}
\begin{tabularx}{\linewidth}{@{}p{0.72in}CCCC@{}}
\toprule
Model & \shortstack{Video/action\\steps} & \shortstack{Generated\\actions} & \shortstack{Executed\\actions} & \shortstack{Latency\\(s/request)} \\
\midrule
LingBot-VA & 25/50 & 32 & 16 & 5.23 \\
Motus & 10/10 & 16 & 16 & 1.49 \\
\midrule
\jamshade\textbf{JAM} & 10/10 & 32 & 16 & \textbf{1.08} \\
\bottomrule
\end{tabularx}
\caption{\textbf{Inference speed} on RTX A5000.}
\label{tab:inference-speed}
\end{table}
Table~\ref{tab:inference-speed} compares end-to-end latency under each method's deployment
configuration. JAM jointly denoises video and action for ten steps, predicts 32 actions, and executes
the first 16, averaging 1.08 seconds per request. This is 28\% lower latency than Motus \citep{motus} and 79\%
lower than LingBot-VA \citep{causalworld} under the listed settings. Because the comparison retains each model's native
denoising schedule and action horizon, it measures deployment throughput rather than isolated
backbone compute.
With two denoising steps, the latency falls to 0.72 seconds per request.

\subsection{Real-world experiments}
\label{sec:real-world}

Table~\ref{tab:real-world} evaluates five tabletop tasks on a Franka Emika arm with a wrist camera and a third-person camera: pick-and-place (bread, noodle), precise placement (ring onto a peg), long-horizon stacking (three blocks), and articulated manipulation (grill lid). Figure~\ref{fig:real-setup} shows the workspace, in-progress JAM rollouts on each task, and
randomized initial states.
Each model is fine-tuned with LoRA on the same 50 teleoperated demonstrations per task (about 45 minutes of data across all tasks) and evaluated over 20 trials with randomized object placements. JAM succeeds in 71 of 100 trials, versus 52 for $\pi_{0.5}$ \citep{pi05}, 49 for LingBot-VA \citep{causalworld}, and 3 for Fast-WAM \citep{fastwam}. Fast-WAM was originally trained on 60 hours of demonstrations for a single task \citep{fastwam}, and it rarely succeeds with our 50 demonstrations per task. JAM outperforms $\pi_{0.5}$ on every task. JAM and LingBot-VA perform comparably on pick-and-place and the grill lid, but only JAM and $\pi_{0.5}$ succeed on ring hanging and block stacking, with JAM highest on both. These results show that JAM transfers to a physical robot from a small demonstration budget.

%% file: Tables/main_panels_a.tex
\begin{table}[t]
\centering\small
\setlength{\tabcolsep}{1.5pt}\renewcommand{\arraystretch}{0.95}\setlength{\abovecaptionskip}{2pt}\hyphenpenalty=10000
\input{Tables/gen_vla_arena}
\caption{\textbf{VLA-Arena.} Mean success over the 33 suite-level cells (11 suites $\times$ levels
L0--L2), computed for every model from the published per-cell values.}
\label{tab:vla_arena}
\vspace{5pt}
\begin{tabularx}{\linewidth}{@{}p{0.68in}CCC@{}}
\toprule
\panelrow{4}{RoboTwin 2.0}
Model & Clean & Random & Mean \\
\midrule
StarVLA & 46.5 & 3.1 & 24.8 \\
$\pi_0$ & 45.1 & 15.8 & 30.4 \\
X-VLA & 68.0 & 20.9 & 44.4 \\
$\pi_{0.5}$ & 69.5 & \textbf{45.2} & 57.3 \\
\midrule
AHA-WAM & 64.3 & 3.2 & 33.7 \\
Fast-WAM & 70.2 & 1.2 & 35.7 \\
ABot-M0 & 57.4 & 30.4 & 43.9 \\
X-WAM & 70.0 & 25.8 & 47.9 \\
\midrule
\jamshade\textbf{JAM} & \textbf{86.6} & 28.2 & \textbf{57.4} \\
\bottomrule
\end{tabularx}
\caption{\textbf{RoboTwin 2.0}, Clean2Random protocol: trained on 50 clean demonstrations per task,
evaluated in clean and randomized scenes.}
\label{tab:robotwin}
\vspace{5pt}
{\setlength{\tabcolsep}{1pt}\begin{tabularx}{\linewidth}{@{}p{0.6in}CCCCC@{}}
\toprule
\panelrow{6}{LIBERO-PRO}
Model & \multicolumn{1}{c}{Goal} & \multicolumn{1}{c}{Spatial} & \multicolumn{1}{c}{Long} & \multicolumn{1}{c}{Object} & \multicolumn{1}{c}{Mean} \\
\midrule
$\pi_0$ & 41.8 & 47.2 & 34.7 & 39.4 & 40.8 \\
$\pi_{0.5}$ & \textbf{52.5} & 48.8 & 44.8 & 54.0 & 50.0 \\
MolmoAct & 35.4 & 41.1 & 30.9 & 45.3 & 38.2 \\
NORA & 33.7 & 42.3 & 27.7 & 41.4 & 36.3 \\
X-VLA & 40.9 & 45.0 & 38.9 & 46.2 & 42.8 \\
\midrule
\jamshade\textbf{JAM} & 49.0 & \textbf{52.4} & \textbf{47.8} & \textbf{58.3} & \textbf{51.9} \\
\bottomrule
\end{tabularx}}
\caption{\textbf{LIBERO-PRO.}}
\label{tab:libero_pro}
\end{table}

%% file: Tables/gen_vla_arena.tex
\begin{tabularx}{\linewidth}{@{}p{0.68in}CCCC@{}}
\toprule
\panelrow{5}{VLA-Arena}
Model & L0 & L1 & L2 & Mean \\
\midrule
$\pi_0$ & \gnum{81.0} & \gnum{38.0} & \gnum{14.9} & \gnum{44.6} \\
$\pi_0$-FAST & \gnum{72.9} & \gnum{35.5} & \gnum{24.9} & \gnum{44.4} \\
$\pi_{0.5}$ & \gnum{69.0} & \gnum{38.4} & \gnum{25.6} & \gnum{44.3} \\
GR00T-N1.6 & \gnum{50.3} & \gnum{23.6} & \gnum{9.5} & \gnum{27.8} \\
\midrule
Motus & \gnum{60.2} & \gnum{35.8} & \gnum{20.7} & \gnum{38.9} \\
DreamZero & \gnum{39.3} & \gnum{20.9} & \gnum{10.8} & \gnum{23.7} \\
\midrule
\jamshade\textbf{\sys} & \gnumb{87.5} & \gnumb{44.9} & \gnumb{26.5} & \gnumb{53.0} \\
\bottomrule
\end{tabularx}

%% file: Tables/libero_standard.tex
\begin{table}[t]
\centering\small
\setlength{\tabcolsep}{1pt}\renewcommand{\arraystretch}{0.95}\setlength{\abovecaptionskip}{2pt}
\begin{tabularx}{\linewidth}{@{}p{0.92in}CCCCC@{}}
\toprule
\panelrow{6}{LIBERO}
Model & \multicolumn{1}{c}{Spatial} & \multicolumn{1}{c}{Object} & \multicolumn{1}{c}{Goal} & \multicolumn{1}{c}{Long} & \multicolumn{1}{c}{Mean} \\
\midrule
OpenVLA & 84.7 & 88.4 & 79.2 & 53.7 & 76.5 \\
$\pi_0$ & 96.8 & 98.8 & 95.8 & 85.2 & 94.1 \\
$\pi_{0.5}$ & \textbf{98.8} & 98.2 & \textbf{98.0} & 92.4 & 96.9 \\
\midrule
WorldVLA~\cite{worldvla} & 87.6 & 96.2 & 83.4 & 60.0 & 81.8 \\
DreamVLA~\cite{dreamvla} & 97.5 & 94.0 & 89.5 & 89.5 & 92.6 \\
UniVLA~\cite{unifiedvla} & 95.4 & 98.8 & 93.6 & 94.0 & 95.5 \\
Light-WAM~\cite{lightwam} & 98.2 & \textbf{99.6} & 97.8 & 93.0 & 97.2 \\
\midrule
\jamshade\textbf{JAM} & 97.4 & 98.8 & 96.6 & \textbf{96.4} & \textbf{97.3} \\
\bottomrule
\end{tabularx}
\caption{\textbf{LIBERO}, original four suites.}
\label{tab:libero-standard}
\end{table}

%% file: Tables/mobile.tex
\begin{table*}[t]
\centering
\small\setlength{\tabcolsep}{2pt}\renewcommand{\arraystretch}{1.0}
\begin{minipage}[t]{.60\linewidth}\vspace{0pt}
\hyphenpenalty=10000
\begin{tabularx}{\linewidth}{@{}p{0.93in}CCCC@{}}
\toprule
\panelrow{5}{RoboCasa365}
Model & \multicolumn{1}{c}{Atomic} & \multicolumn{1}{c}{Seen} & \multicolumn{1}{c}{Unseen} & \multicolumn{1}{c}{Mean} \\
\midrule
DP & 15.7 & 0.2 & 1.2 & 6.1 \\
$\pi_0$ & 34.6 & 6.1 & 1.1 & 14.7 \\
$\pi_{0.5}$ & 39.6 & 7.1 & 1.2 & 16.9 \\
GR00T-N1.5 & 43.0 & 9.6 & 4.4 & 19.9 \\
\midrule
GigaWorld-Policy & 44.4 & \textbf{11.8} & 2.9 & 20.6 \\
\midrule
\jamshade\textbf{JAM} & \textbf{48.8} & 10.2 & \textbf{7.1} & \textbf{23.1} \\
\bottomrule
\end{tabularx}
\caption{\textbf{RoboCasa365 mobile manipulation.} Atomic skills and seen/unseen compositions; Mean is weighted by task count (18 atomic, 16 seen, 16 unseen tasks).}
\label{tab:robocasa365}
\end{minipage}\hfill
\begin{minipage}[t]{.36\linewidth}\vspace{0pt}
\begin{tabularx}{\linewidth}{@{}p{0.82in}C@{}}
\toprule
\panelrow{2}{RoboCasa-GR1}
Model & Success Rate \\
\midrule
$\pi_0$ & 13.6 \\
$\pi_{0.5}$ & 37.0 \\
GR00T-N1.5 & \textbf{48.0} \\
StarVLA & 47.8 \\
\midrule
UWM & 14.2 \\
\midrule
\jamshade\textbf{JAM} & 39.3 \\
\bottomrule
\end{tabularx}
\caption{\textbf{RoboCasa-GR1 humanoid.} Over all 24 tabletop tasks.}
\label{tab:mobile}
\end{minipage}
\end{table*}

%% file: Figures/gen_inverse_b.tex
\includegraphics{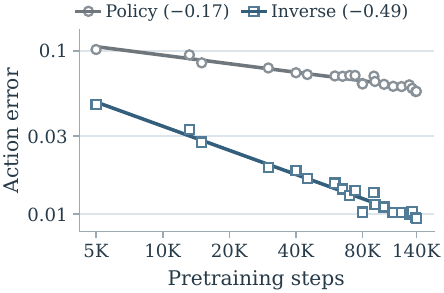}

%% file: Tables/real_world.tex
\begin{table}[t]
\centering
\small
\setlength{\tabcolsep}{2pt}\renewcommand{\arraystretch}{1.08}
\begin{tabularx}{\linewidth}{@{}lCCCCCC@{}}
\toprule
Model & Bread & Ring & Stack & Grill & Noodle & Total \\
\midrule
$\pi_{0.5}$ & 14 & 9 & 2 & 15 & 12 & 52 \\
\midrule
Fast-WAM & 0 & 0 & 0 & 3 & 0 & 3 \\
LingBot-VA & \textbf{18} & 0 & 0 & 17 & 14 & 49 \\
\midrule
\jamshade\textbf{JAM} & 17 & \textbf{12} & \textbf{5} & \textbf{19} & \textbf{18} & \textbf{71} \\
\bottomrule
\end{tabularx}
\caption{\textbf{Real-world results.} Successes out of 20 trials per task on a Franka Emika arm; Total is out of 100.}
\label{tab:real-world}
\end{table}

%% file: Sections/5_Conclusion.tex
\section{Conclusion}
\label{sec:conclusion}
JAM makes reciprocity explicit in world-action pretraining. Separate world and action streams
exchange information at every coupled layer, and Motion Tracks provide a shared
visual interface across native robot commands and action-free human motion. These architectural
choices yield a strong generalist: the shared 140K foundation checkpoint, adapted through fine-tuning,
performs competitively with state-of-the-art VLA policies and world-action
models across single-arm, bimanual, mobile, and humanoid embodiments. JAM also transfers to a physical
Franka arm with LoRA fine-tuning on 50 demonstrations per task. Finally, performance improves
consistently with pretraining compute and model capacity and does not yet saturate at our largest
scale, suggesting that the architecture may benefit further from additional compute and larger
models. Controlled comparisons show that the gain from world--action coupling arises during pretraining and
requires both directions, whereas at test time the future need not be generated: without retraining, the same
weights act as an action-only policy that matches or exceeds
joint sampling on humanoid and mobile manipulation, and as an inverse-dynamics model
whose advantage over the policy grows with pretraining. Together, these findings support reciprocal learning of actions and their visual effects as a scalable foundation for cross-embodiment control.

\paragraph{Limitations.}
For the real-world experiments, LoRA-based fine-tuning keeps adaptation
substantially lighter than foundation pretraining. JAM remains weaker than the strongest
VLA policies under severe visual perturbation, as reflected in the randomized scenes of
RoboTwin 2.0; we primarily attribute this to the limited scale and quality of our training data, particularly the lack of perturbation-augmented and multi-view trajectories, though the current dataset represents the best we could curate under our resource constraints. Our real-world evaluation covers five
tabletop tasks on a single robot, and our scaling study stops at 6B parameters; broader physical
evaluation and larger models are left to future work.

%% file: Sections/A_Appendix.tex
\section*{Appendix}
\widowpenalty=10000\clubpenalty=10000
\addcontentsline{toc}{section}{Appendix}
\renewcommand{\thesubsection}{\Alph{subsection}}
\renewcommand{\thesubsubsection}{\thesubsection.\arabic{subsubsection}}
\setcounter{subsection}{0}

\subsection{Implementation and training details}
\label{app:details}

\subsubsection{Model interface and prediction targets}
\label{app:interface}

\textbf{Conditioning and backbone.}
JAM conditions on the current visual observation, a language instruction, and
available proprioceptive state. Frozen video and text encoders provide the
representations used by the generative model. The world stream inherits the
latent embeddings, transformer blocks, and output projection of a pretrained
video transformer. The action stream has its own projections and residual
computation and exchanges information with the world stream through
MM-DiT-style joint attention. Language conditions both streams through
cross-attention rather than becoming a third stream in the world--action
exchange. The current observation remains a clean visual prefix. State is
also a clean condition, represented by a learned null token when unavailable,
and is excluded from the generation loss.

\textbf{Prediction horizons and coordinates.}
The model predicts 32 action steps in an 80-dimensional typed layout. Motion
Tracks span 16 future steps, with each point represented by two displacement
coordinates and one observability coordinate. The action stream contains
49 tokens: one state token, 32 action tokens, and 16 Motion Track tokens.
Shared slots provide storage for source-specific coordinates. Table~\ref{tab:app-interface}
summarizes the roles of the inputs and targets.

\begin{table}[!htbp]
\centering
\small
\setlength{\tabcolsep}{5pt}
\renewcommand{\arraystretch}{1.13}
\begin{tabularx}{\linewidth}{@{}p{0.20\linewidth}p{0.27\linewidth}>{\raggedright\arraybackslash}X@{}}
\toprule
\textbf{Component} & \textbf{Representation} & \textbf{Role in JAM} \\
\midrule
Current observation & Encoded visual prefix & Clean context for future prediction. \\
Language instruction & Frozen text features & Conditions both generative streams. \\
Proprioceptive state & One state token & Clean action context; learned null token when absent. \\
Future observations & Video latents & Generated world target. \\
Native actions & 32 steps; typed layout & Generated commands retaining source-specific control coordinates. \\
Motion Tracks & 16 steps; displacement and observability & Generated image-space effects of motion. \\
\bottomrule
\end{tabularx}
\caption{\textbf{Conditioning and prediction interface.} State and current
observations supply context; future video, native actions, and
Motion Tracks supply generation targets.}
\label{tab:app-interface}
\end{table}

\textbf{Native controls and shared visual effects.}
Source adapters place available end-effector, gripper, and joint coordinates
in the typed action layout while preserving rotation geometry and a common
gripper convention. Sharing a layout does not make different embodiments'
controls physically interchangeable. Native actions specify how a robot
acts, whereas Motion Tracks describe the resulting visible change in image
space. Tracks measure image-normalized displacement from an observation-time
anchor and include observability, as defined in the main text. Dedicated
track projections and noise-dependent adaptive normalization allow these
targets to participate in the action stream's reciprocal exchange with the
world stream.

\textbf{Independent corruption.}
For each generated modality $m\in\{w,a,\mathrm{tr}\}$, JAM independently
samples Gaussian noise and a corruption level, using
\begin{equation}
 x^m_{\tau_m}=(1-\tau_m)x^m+\tau_m\epsilon^m,
 \qquad u^m=\epsilon^m-x^m.
 \label{eq:app-flow}
\end{equation}
Thus, $\tau_m=0$ denotes the clean target and $\tau_m=1$ its fully noised
endpoint. The velocity sign follows this convention throughout training.

\subsubsection{Foundation optimization and data mixture}
\label{app:optimization}

\textbf{Foundation optimization.}
The world, native-action, and Motion Track objectives receive equal scalar
weights.

\textbf{Data mixture.}
Pretraining combines real-robot demonstrations, simulated trajectories,
and egocentric video. Dataset sources include DROID~\citep{droid},
BridgeData V2~\citep{bridge}, RoboMIND~\citep{robomind}, RoboCOIN,
InternData, RoboCasa365~\citep{robocasa365}, EgoDex~\citep{egodex},
Ego4D~\citep{ego4d}, and EPIC-KITCHENS-100~\citep{epickitchens}.
Table~\ref{tab:corpus} groups them by data domain. Sampling probabilities
are assigned at the source-family level; the reported domain percentages
are the aggregate sampling allocations. They describe training exposure,
not the proportions of raw videos, recording hours, episodes, or examples
with action or Motion Track labels.

\begin{table}[!htbp]
\centering
\small
\setlength{\tabcolsep}{5pt}
\renewcommand{\arraystretch}{1.17}
\begin{tabularx}{\linewidth}{@{}p{0.19\linewidth}>{\raggedright\arraybackslash}Xr@{}}
\toprule
\textbf{Domain} & \textbf{Datasets} & \textbf{Sampling (\%)} \\
\midrule
Real robot & DROID; BridgeData V2; RoboMIND; InternData; RoboCOIN & 44.86 \\
\addlinespace[3pt]
Simulation & InternData; RoboCasa365 human demonstrations and MimicGen & 46.97 \\
\addlinespace[3pt]
Egocentric video & EgoDex (including Extra and Short); Ego4D; EPIC-KITCHENS-100 & 8.17 \\
\midrule
\textbf{Total} & & \textbf{100.00} \\
\bottomrule
\end{tabularx}
\caption{\textbf{Pretraining mixture.} Dataset variants are grouped under
their dataset names. Sampling is allocated at the source-family level;
the domain totals do not specify individual dataset weights or label coverage.}
\label{tab:corpus}
\end{table}

\subsubsection{Simulation benchmarks and evaluation}
\label{app:simulation}

The pretrained model is adapted to the observations, native action
interface, and demonstrations of each downstream benchmark. Adaptation
retains reciprocal training. The evaluation setting is defined by each
benchmark's task suite and rollout protocol, rather than by a common
random split of individual trajectory frames. Of the evaluated benchmarks, only RoboCasa365
contributes data to the pretraining mixture, through its official pretraining splits
(Table~\ref{tab:corpus}); demonstrations of the other benchmarks are not part of it, although robot
types such as the ALOHA bimanual arm and the Franka arm also occur in pretraining sources.
Table~\ref{tab:app-benchmarks} summarizes the six benchmark families and
the metrics used in this paper.

\begin{table}[!htbp]
\centering
\small
\setlength{\tabcolsep}{5pt}
\renewcommand{\arraystretch}{1.16}
\begin{tabularx}{\linewidth}{@{}p{0.20\linewidth}>{\raggedright\arraybackslash}X p{0.23\linewidth}@{}}
\toprule
\textbf{Benchmark} & \textbf{Evaluation setting} & \textbf{Reported metrics} \\
\midrule
VLA-Arena & Language-conditioned single-arm tasks in eleven suites (safety, distractors, extrapolation, long horizon) at three difficulty levels. & Success per level, mean over suite-level cells \\
\addlinespace[3pt]
RoboTwin 2.0 & Bimanual tasks under clean and randomized conditions. & Clean, Random, Mean \\
\addlinespace[3pt]
LIBERO & Original Spatial, Object, Goal, and Long suites. & Suite success and average \\
\addlinespace[3pt]
LIBERO-PRO & Perturbed evaluations organized by the four LIBERO suites. & Suite success and mean \\
\addlinespace[3pt]
RoboCasa365 & Atomic skills and seen/unseen composite tasks in kitchen environments. & Atomic, Seen, Unseen, Mean \\
\addlinespace[3pt]
RoboCasa-GR1 & Humanoid manipulation across 24 tabletop tasks. & Mean task success \\
\bottomrule
\end{tabularx}
\caption{\textbf{Simulation evaluation overview.} Each benchmark supplies
its own task definitions and success checks; all six are reported in the main text.}
\label{tab:app-benchmarks}
\end{table}

\textbf{VLA-Arena.}
The benchmark~\citep{zhang2026vlaarena} groups language-conditioned tasks into eleven suites (five safety,
two distractor, three extrapolation, and one long-horizon suite) at three difficulty levels, L0--L2.
We adapt the shared 140K foundation checkpoint on the official L0 training set and evaluate all 33 suite--level cells
with the official evaluator. The reported score is the unweighted mean of the 33 cell success rates,
which equals the leaderboard's averaging over levels and then suites.

\textbf{Standard LIBERO.}
The four reported suites contain ten tasks each and provide demonstrations
for policy learning together with task definitions and prescribed initial
states for rollout evaluation. Spatial, Object, and Goal vary different
aspects of manipulation, while Long contains extended-horizon tasks.
Evaluation measures task completion in new rollouts of these tasks rather
than prediction accuracy on demonstration frames~\citep{libero}.

\textbf{LIBERO-PRO.}
This evaluation extends the LIBERO task interface with controlled test
variations: it defines perturbations of objects, positions,
instruction semantics, task goals, and environments, and groups the results
by Goal, Spatial, Long, and Object in our main table~\citep{liberopro}.
The original LIBERO score and the robustness score remain separate:
high performance on the original tasks does not establish robustness to
these changes.

\textbf{RoboTwin 2.0.}
The benchmark~\citep{robotwin} supplies task demonstrations and separate rollout evaluations
for bimanual manipulation. Clean evaluation measures execution under the
nominal setting, while randomized evaluation introduces changes such as
clutter, lighting, backgrounds, table height, and language. We report both
conditions and their mean. Every entry of Table~\ref{tab:robotwin} is trained on the 50 clean
demonstrations per task and evaluated under both conditions (Clean2Random). Results trained with
additional randomized demonstrations, such as the 2{,}500 clean plus 25{,}000 randomized demonstrations
used by Fast-WAM~\citep{fastwam}, follow a different protocol and are not comparable to this table.

\textbf{RoboCasa365.}
The benchmark organizes target-task demonstrations and evaluation into
Atomic-Seen, Composite-Seen, and Composite-Unseen groups. These correspond
to the Atomic, Seen, and Unseen columns in the main text.
Results retain the benchmark's distinction between atomic execution and
longer compositions~\citep{robocasa365}.

\textbf{RoboCasa-GR1.}
The GR1 evaluation uses the released humanoid tabletop demonstration data
for adaptation and the corresponding simulator tasks for rollout testing.
Success is averaged over all 24 tasks, following the evaluation setting
associated with the GR00T-N1.5 reference~\citep{isaacgr00tn15robocasa}.
This setting is reported separately from RoboCasa365 mobile manipulation.

\subsubsection{Interpretation of ablations and inference settings}
\label{app:study-definitions}

\textbf{Coupling and Motion Track ablations.}
The architecture comparison holds the data, parameter budget, optimization,
and adaptation settings fixed while changing the world--action interaction.
The cross-attention variant uses a separate other-stream attention sublayer
after within-stream self-attention; the shared-residual joint-attention
variant places both modalities in one residual sequence. JAM retains
stream-specific projections and residual states while allowing both streams
to attend to the combined keys and values.
Motion Track \emph{coverage} is the proportion of examples carrying track
labels, whereas track \emph{form} specifies the spatial support of the
tracked points at fixed labeled exposure. Neither quantity is a data-domain
sampling percentage.
Both Motion Track ablations and the scaling study report VLA-Arena success; for the scaling fits, $100-P$ is
the residual error of the VLA-Arena success $P$.

\begin{table}[!htbp]
\centering
\small
\setlength{\tabcolsep}{5pt}
\renewcommand{\arraystretch}{1.14}
\begin{tabularx}{\linewidth}{@{}p{0.25\linewidth}>{\raggedright\arraybackslash}X@{}}
\toprule
\textbf{Experiment} & \textbf{Setting and interpretation} \\
\midrule
Inference-speed study & RTX A5000; JAM uses 10 video and 10 action denoising steps, predicts 32 actions, and executes 16; latency is 1.08~s/request. \\
\addlinespace[3pt]
Real-world evaluation & Demonstrations recorded at 15~Hz; each model executes 24 actions per predicted chunk. \\
\bottomrule
\end{tabularx}
\caption{\textbf{Distinct inference and execution settings.} The speed
comparison measures end-to-end deployment latency under each method's
listed configuration, rather than isolated backbone compute. Its executed
action horizon differs from the real-world evaluation.}
\label{tab:app-inference}
\end{table}

\subsubsection{Real-world adaptation and evaluation}
\label{app:real-world-details}

For the real-world experiments in Section~\ref{sec:real-world}, JAM,
$\pi_{0.5}$~\citep{pi05}, LingBot-VA~\citep{causalworld}, and
Fast-WAM~\citep{fastwam} are all fine-tuned with low-rank adaptation
(LoRA). Each model is trained for 20,000 steps on the same 50 teleoperated
demonstrations per task. Data are collected at 15~Hz on a Franka Emika arm
with a wrist camera and a third-person camera. All four models execute
24 actions per predicted chunk during evaluation.

\begin{table}[!htbp]
\centering
\small
\setlength{\tabcolsep}{5pt}
\renewcommand{\arraystretch}{1.12}
\begin{tabularx}{\linewidth}{@{}p{0.15\linewidth}>{\raggedright\arraybackslash}Xrr@{}}
\toprule
\textbf{Task} & \textbf{Manipulation objective} & \textbf{Train demos} & \textbf{Eval. trials} \\
\midrule
Bread & Place bread into the bowl. & 50 & 20 \\
Ring & Place the ring onto the peg. & 50 & 20 \\
Stack & Stack three blocks. & 50 & 20 \\
Grill & Close the articulated grill lid. & 50 & 20 \\
Noodle & Place noodles into the pan. & 50 & 20 \\
\midrule
\textbf{Total} & & \textbf{250} & \textbf{100} \\
\bottomrule
\end{tabularx}
\caption{\textbf{Real-world task protocol.} Demonstration counts are shared
across the four compared models; evaluation trial counts are per model.
Object placements are randomized during evaluation.}
\label{tab:app-real-world}
\end{table}

These tasks span pick-and-place, precise alignment, multi-step stacking,
and articulated-object manipulation. Per-task results count successful
trials; the total aggregates all 100 trials, giving JAM a $71\%$ overall
success rate.

\subsection{Backbones and experimental baselines}
\label{app:baseline-reference}

\textbf{JAM backbone.} The world stream inherits the 30 transformer blocks (width 3072), latent embeddings,
and output projection of the Wan2.2-TI2V-5B video model \citep{wan}, about 5.0B parameters. The action
stream has 30 blocks of width 1024 with a feed-forward multiplier of 4 and its own attention projections into
the shared head geometry, about 1.0B parameters, for 6.02B trainable parameters in total. The
video autoencoder and the text encoder are frozen and not counted.

\textbf{Baselines.}
The generalist VLA comparisons cover OpenVLA, an open 7B policy
\citep{openvla}; NORA, a compact open generalist \citep{nora}; and $\pi_0$ and
$\pi_{0.5}$, which use flow-based action generation and heterogeneous
co-training \citep{pi0,pi05}. $\pi_0$-FAST adds frequency-space action
tokenization \citep{fast}. X-VLA targets scalable cross-embodiment
transfer \citep{xvla}. StarVLA provides a modular VLA implementation
\citep{starvla}. MolmoAct adds spatial action reasoning \citep{molmoact},
while ABot-M0 learns a low-dimensional action manifold
\citep{yang2026abotm0vlafoundationmodel} and GR00T-N1.5 targets generalist
humanoid control \citep{grootn1,grootn15}. Its RoboCasa365 results follow
the benchmark report \citep{robocasa365}, and its RoboCasa-GR1 result
follows NVIDIA's official N1.5 evaluation \citep{isaacgr00tn15robocasa}.
GR00T-N1.6, a later release of the same model family, enters through the
VLA-Arena leaderboard \citep{zhang2026vlaarena}.

World-action baselines include Fast-WAM with action prediction that avoids test-time
future imagination \citep{fastwam}. Motus learns a latent
action world model \citep{motus}; DreamZero uses a world action model as a
zero-shot policy \citep{wamzeroshot}; and LingBot-VA models video and
action autoregressively with chunk-causal attention \citep{causalworld}. AHA-WAM adapts prediction horizons and
routes context asynchronously \citep{ahawam}; X-WAM unifies action
decoding with video and depth generation \citep{guo2026unified4dworldaction};
GigaWorld-Policy emphasizes efficient action-centered modeling
\citep{gigaworldpolicy}; and UWM couples video and action diffusion
\citep{uwm}. Diffusion Policy provides the task-specific action-space
denoising baseline \citep{diffusionpolicy}. On LIBERO, we additionally
compare with WorldVLA, an autoregressive action world model
\citep{worldvla}; DreamVLA, which forecasts comprehensive world knowledge
before acting \citep{dreamvla}; UniVLA, which models vision, language, and
action as one token sequence \citep{unifiedvla}; and Light-WAM, an
efficient world action model with state-fusion action decoding
\citep{lightwam}.